\documentclass[11pt]{article}
\usepackage[margin=1in]{geometry}
\usepackage[T1]{fontenc}
\usepackage{lmodern}
\usepackage{microtype}
\usepackage{amsmath,amssymb}
\usepackage{booktabs}
\usepackage{graphicx}
\usepackage[numbers,sort&compress]{natbib}
\usepackage{url}
\usepackage[hidelinks]{hyperref}
\usepackage{xcolor}

\input{generated/numbers.tex}

\newcommand{\pp}{\,pp}

\title{Which gates matter? An empirical study of post-detection alert filtering for low-count business metrics}
\author{Muhammad Awais Akram\thanks{Corresponding author.}\\ \small Bahria University, Pakistan\\ \small\texttt{awaisakram64@gmail.com}
\and Muhammad Sufiyan Aasim\\ \small Bahria University, Pakistan\\ \small\texttt{sufiyanaasim@outlook.com}}
\date{December 2026}

\begin{document}
\maketitle

\begin{abstract}
An alert filter can suppress repeated notifications while also hiding incidents. We evaluated four filters in 12 configurations across six detectors on \V{meta.nlow} low-count and \V{meta.nhigh} high-volume daily sales series from M5. We recalibrated thresholds under a common ceiling of three alerts per 100 monitor-days and measured recall on injected faults.
Cooldown was the only individual filter to increase recall by at least five percentage points in any primary comparison, with gains up to \V{pre.high.poisson.G4.B3.gain}\pp{} on high-volume series. The sole low-count gain above five points fell below that criterion in two post-hoc checks, one requiring the correct alert direction and one using a finer calibration grid.
Drop-only filtering reduced recall across the mixed fault set but improved direction-aware recall for low-count downward faults. Without filters, a Poisson CUSUM detected \V{h3.dir.none.cusum.recall}\% of low-count downward faults with the correct direction, compared with at most \V{h3.dir.none.sdmax}\% for five single-day detectors. Its advantage was greatest for sustained decreases.
Applying M5 thresholds to unlabelled GA4 segments produced widely varying alert volumes.

\end{abstract}

% ======================================================================
\section{Introduction}

Many teams monitor daily counts such as orders, sign-ups, tracking events or the sales of one product in one store. A detector compares each day with an expected value and raises a candidate alert when the gap is large. Teams then filter candidate alerts with simple rules, which we call \emph{gates}: ignore series below a minimum volume, alert only on drops, suppress an alert that reverses a recent alert, and stay quiet for a few days after an alert. Monitoring tools expose some of these controls directly; Prometheus, for example, can require a condition to persist before an alert fires and can limit how often a notification repeats~\cite{promrules,promam}. Gates are usually added one at a time, each justified by a noisy week, and few teams know which gates earn their place. The question is harder than it looks, for two reasons.

At a fixed threshold, each configuration emits a subset of the raw signals, so it cannot improve recall relative to the raw detector. This argument does not order two filtered streams. Removing an upward signal before cooldown can let a subsequent drop through. Hundman et al.~\cite{hundman2018} found that pruning increased precision from 48.9\% to 87.5\% while recall fell from 84.8\% to 80.0\%. A team with a limit on notifications can lower the detector threshold after filtering. Heydari and Nyarko~\cite{heydari2026} identify recalibrating for each post-processing setting as an open question. We study that question for daily business metrics.

The second difficulty is sparse demand. When a series averages one sale per day, an observed zero offers little evidence for a drop. Renz et al.~\cite{renz2023} document how detection quality degrades at low counts. An alerting policy for a sustained decline may therefore differ from one for a missing day.

We use the M5 sales data~\cite{makridakis2022} to study three questions.
\begin{itemize}
\item Which individual gates recover at least five percentage points of recall after recalibration?
\item How do time-based filters compare with value-based filters when both increases and decreases matter?
\item How well does an accumulating count detector identify low-count decreases compared with single-day bands?

\end{itemize}

% ======================================================================
\section{Related work}

\paragraph{Post-detection processing.}
Garg et al.~\cite{garg2021} separate modelling, scoring and thresholding, and show that point-adjusted F1 can give a random detector a score of 0.96, so evaluation choices can dominate model choices. Hundman et al.~\cite{hundman2018} add a pruning step that trades a little recall for much higher precision. Heydari and Nyarko~\cite{heydari2026} apply a fixed four-step recipe (dilation, merge gap, minimum length, cooldown) under an alarm budget on industrial control data and vary it at fixed thresholds. In cloud operations, AlertGuardian~\cite{yu2026} denoises whole alert streams and Bhukar et al.~\cite{bhukar2024} learn suppression policies from alert history. We instead attribute recall to individual gates, recalibrate the threshold for every gate configuration, and study daily low-count business series.

\paragraph{Alarm management and process control.}
Process-industry alarm design uses delay timers, deadbands and filters to remove nuisance alarms, trading false alarms against missed alarms and detection delay~\cite{izadi2009,adnan2011,gyasi2022,rahimi2024}; our time-based gates are close relatives. In statistical process control, supplementary runs rules make Shewhart charts react to patterns over several points~\cite{champ1987,koutras2007,antzoulakos2007}, and lower-side runs rules address Poisson-type processes with very low means, where attribute charts have no useful lower limit~\cite{mamzeridou2023}. The cumulative-sum chart~\cite{page1954} and its version for counts~\cite{lucas1985} accumulate evidence over time; we use the Poisson CUSUM as the count-aware alternative to single-day bands.

\paragraph{Evaluation practice.}
We fix the budget before comparing detectors~\cite{blakely2026}. We also report seeds and test sensitivity to the matching rule~\cite{lyu2026}.

% ======================================================================
\section{Setup}
\label{sec:setup}

\paragraph{Task.}
Detectors use earlier observations to predict an expected count and score the current observation. An alert is a threshold crossing that survives filtering. We count all calibration alerts against a ceiling of $B$ per 100 monitor-days. A clean period has no injected faults. Historical data may contain genuine events.

\paragraph{Data.}
We use the M5 daily unit sales of Walmart products~\cite{makridakis2022}, obtained from Zenodo record 12636070 (listed as CC BY~4.0), and take the last 1{,}095 days of each series: 365 warm-up days (never scored), 365 clean calibration days and 365 test days with planted faults. We mask 24--26 December from scoring and fault placement. The \textbf{low-count arm} has \V{meta.nlow} item--store series, a seeded sample stratified by category from series whose window mean is 0.5 to 5 units per day and whose every year averages at least 0.25 per day. The \textbf{high-volume arm} has \V{meta.nhigh} store--department aggregates with a mean above 50 units per day. A separate pilot set (\V{meta.nlowpilot} low-count and \V{meta.nhighpilot} high-volume series, never reused) set the fault magnitudes before the main run. For a case study we also use daily event counts by event, device and country from Google's public obfuscated GA4 e-commerce sample (1~November 2020 to 31~January 2021). We found no explicit licence for this dataset, so we release only our query and aggregate results, not data rows.

\paragraph{Planted faults.}
In each test year we plant four non-overlapping faults per series, at least 21 days apart, for each of \V{meta.seeds} seeds. Fault kinds are spike, drop, level shift up and down (28 days), outage (value set to zero) and double firing (value doubled); spikes, drops and double firing last 1, 3, 7 or 14 days and outages 1, 2, 3 or 7 days. Magnitudes are symmetric on the log scale: an increase multiplies the expected count by $1+m$ and a decrease by $1/(1+m)$, with $m=\V{meta.mlow}$ on low-count and $m=\V{meta.mhigh}$ on high-volume series. These values were chosen on the pilot set by a pre-declared rule (median no-gate recall closest to 0.55). Decreases thin the observed counts binomially and increases add Poisson events, so each series keeps its own noise; outages set the count to zero and double firing doubles it.

% ======================================================================
\section{Methods}
\label{sec:methods}

\paragraph{Expected value.}
All count-based detectors share one expected value $\lambda_t = \ell_t \cdot w_t$, where $w_t$ is the weekday multiplier estimated from the trailing 364 days and $\ell_t$ is the 28-day trailing mean of the deseasonalised series. Only data before day $t$ is used.

\paragraph{Detectors.}
Each detector produces a signed daily score (positive for upward deviations) and alerts when $|\text{score}| \geq k$:
\begin{enumerate}
\item \textbf{Rolling $z$-score}: the deseasonalised value $x_t/w_t$ against the trailing 28-day mean and standard deviation of the deseasonalised series (standard deviation floor 0.5).
\item \textbf{SARIMA}$(1,1,1)(1,1,1)_7$ fitted once on the warm-up year and run forward with fixed parameters~\cite{seabold2010}; the score is the one-step-ahead residual divided by the residual standard deviation on the warm-up year.
\item \textbf{Poisson band}: signed $-\log_{10}$ of the smaller tail probability of $x_t$ under Poisson$(\lambda_t)$.
\item \textbf{Negative-binomial band}: the same with variance $\phi_t\lambda_t$, where the dispersion $\phi_t \geq 1$ is estimated from the trailing 56 days of the deseasonalised series.
\item \textbf{$c$-chart}: $(x_t-\lambda_t)/\sqrt{\max(\lambda_t, 0.25)}$.
\item \textbf{Poisson CUSUM}~\cite{page1954,lucas1985}: two one-sided log-likelihood-ratio sums designed for a doubling or halving of $\lambda_t$, each reset to zero after it signals.
\end{enumerate}

\paragraph{Gates.}
Gates act on the detector's signals in the fixed order G1$\to$G2$\to$G3$\to$G4. The value-based gates are \textbf{G1 minimum volume}, which suppresses signals when $\lambda_t < 1$, and \textbf{G2 drop-only}, which suppresses every upward signal. The time-based gates are \textbf{G3 opposite-direction check}, which suppresses a signal if an opposite-direction alert was emitted in the previous 6 days, and \textbf{G4 cooldown}, which suppresses a signal within 3 days of the last emitted alert. We found public documentation for persistence and repeat-limiting controls~\cite{promrules,promam}, but not for minimum-volume or direction filters, so we treat all four as common heuristics rather than a documented standard. We evaluate 12 configurations: none, each gate alone, all four, all four minus each gate, value \{G1, G2\} and time \{G3, G4\}.

\paragraph{Budget calibration.}
For each arm, detector and configuration we select the smallest candidate threshold whose pooled calibration rate after filtering is at most $B$. The primary ceiling is $B=3$ and the secondary ceiling is $B=1$. We use 60 quantiles of nonzero absolute scores, collapsing duplicates, or 80 geometrically spaced thresholds in $[0.5,50]$ for CUSUM. When no threshold meets the ceiling, we flag the cell and report the final grid point. At $B=3$ the achieved rates span \V{cap.min}--\V{cap.max} alerts per 100 days.

\paragraph{Matching.}
For a fault on days $[s,e]$, the primary rule credits any alert in $[s,e+2]$, truncated at test end. The post-hoc direction-aware rule also requires the correct sign. Both rules use the same alerts. Test false-alert rates count alerts outside these windows per 100 unmasked test days, including days inside windows in the denominator. Precision is the fraction of alerts inside any window. We report this per configuration because unmatched alerts have no unique fault type. The supplement gives matched alert counts, recall and first-alert delay conditional on detection by type and duration.

% ======================================================================
\section{Experiments}
\label{sec:experiments}

\paragraph{Hypotheses and decision rules.}
The project describes an internal plan prepared before the main run. The first public repository commit contains both the plan and the results. We distinguish the planned comparisons from subsequent checks.
\begin{itemize}
\item \textbf{RQ1 (K1).} Does any single gate raise recall at $B=3$ by at least 5\pp{} over no gates, with a 95\% confidence interval excluding zero, in either arm? If not, we report a null result.
\item \textbf{RQ2 (H1).} Let $T$ and $V$ be recall gains over no gates for the time and value pairs. The written decision rule is $T\geq 2V$. The analysis script also requires $T>0$. We report both decisions and the paired difference $T-V$.
\item \textbf{RQ3 (H3).} On low-count downward faults (drop, shift down, outage), does the Poisson CUSUM beat every single-day detector by at least 5\pp{} at $B=3$? H3 was informed by the pilot and stated before the main run.
\end{itemize}

\paragraph{Statistics.}
We average recall within each series, then weight series equally. Paired gains use the same series and fault draws. Percentile intervals resample series 2{,}000 times and hold the thresholds fixed. K1 uses an unadjusted 95\% interval and an effect-size criterion. Separately, for this revision we test paired differences with 49{,}999 random sign flips under independent sign symmetry across series. The two-sided Monte Carlo probability counts absolute sums at least as large as observed, adding one to both count and denominator. Holm adjustment~\cite{holm1979} covers 11 contrasts within each arm, detector, budget and matching rule. These tests are exploratory. The supplement preserves the earlier bootstrap tail estimates.

\paragraph{Additional checks for this revision.}
We compare cooldown with no gates at $B=3$ for the Poisson band, $c$-chart and rolling $z$. We rerun calibration with 600 quantiles. Separately, we resample whole stores 2{,}000 times, reselecting thresholds on the original candidate grid in each draw and weighting test series by their store multiplicity. We also examine unchanged injections, individual durations, downward-only objectives and the timing of credited alerts. All these checks are post hoc.

\paragraph{Scale and compute.}
The \V{inj.total} injected windows yield \V{meta.faultrows} evaluations across \V{meta.calcells} operating points in \V{meta.runtime}\,s on \V{meta.workers} workers. For high-volume CUSUM, \V{meta.infeasible} configurations including the baseline exceed $B=1$ (rates \V{meta.infeasible.ratemin}--\V{meta.infeasible.ratemax}). At $B=3$, \V{meta.bottomgrid} configurations use the lowest threshold. We treat these boundary results as descriptive.

% ======================================================================
\section{Results}
\label{sec:results}

\begin{table}[t]
\centering
\caption{Recall gain over no gates at $B=3$ false alerts per 100 monitor-days, in percentage points. Each cell shows primary / direction-aware matching. The \emph{none} row gives recall in \%. $^{*}$: Holm-adjusted $p<0.05$. Thresholds are recalibrated for every cell. On high-volume series G1 never suppresses a signal, so G1 equals none and value equals G2. Full tables with 95\% confidence intervals are in Appendix~\ref{app:tables}.}
\label{tab:gates}
\small
\resizebox{\linewidth}{!}{% Generated by scripts/m5_paper_assets.py. Do not edit.
\begin{tabular}{lrrrrrr}
\toprule
Configuration & Rolling $z$ & SARIMA & Poisson & Neg.\ bin. & $c$-chart & CUSUM \\
\midrule
\multicolumn{7}{l}{\textit{Low-count arm (200 series)}} \\
none & 46.8 / 36.0 & 38.7 / 35.1 & 42.2 / 35.9 & 44.3 / 36.5 & 46.0 / 36.4 & 56.3 / 54.9 \\
G1 min.\ volume & $-$10.3$^{*}$ / $-$2.6$^{*}$ & $-$2.4$^{*}$ / $-$0.9 & $-$5.6$^{*}$ / $-$1.5$^{*}$ & $-$7.6$^{*}$ / $-$2.1$^{*}$ & $-$8.8$^{*}$ / $-$2.7$^{*}$ & $-$7.3$^{*}$ / $-$6.9$^{*}$ \\
G2 drop-only & $-$24.7$^{*}$ / $-$28.3$^{*}$ & $-$8.9$^{*}$ / $-$26.6$^{*}$ & $-$14.6$^{*}$ / $-$25.5$^{*}$ & $-$17.8$^{*}$ / $-$25.9$^{*}$ & $-$18.8$^{*}$ / $-$26.3$^{*}$ & $-$13.3$^{*}$ / $-$26.6$^{*}$ \\
G3 opposite dir. & 0.0 / 0.0 & +1.8$^{*}$ / +1.1$^{*}$ & +2.9$^{*}$ / +1.9$^{*}$ & $-$0.3$^{*}$ / $-$0.3$^{*}$ & 0.0 / 0.0 & +0.9$^{*}$ / +0.4 \\
G4 cooldown & $-$0.7$^{*}$ / $-$0.7$^{*}$ & +3.8$^{*}$ / +2.5$^{*}$ & +5.5$^{*}$ / +3.9$^{*}$ & +2.1$^{*}$ / +1.1$^{*}$ & +2.0$^{*}$ / +0.9$^{*}$ & +1.2$^{*}$ / +1.0$^{*}$ \\
value \{G1,G2\} & $-$24.7$^{*}$ / $-$28.4$^{*}$ & $-$9.5$^{*}$ / $-$27.0$^{*}$ & $-$14.6$^{*}$ / $-$25.5$^{*}$ & $-$17.8$^{*}$ / $-$25.9$^{*}$ & $-$18.8$^{*}$ / $-$26.3$^{*}$ & $-$18.4$^{*}$ / $-$32.7$^{*}$ \\
time \{G3,G4\} & $-$0.7$^{*}$ / $-$0.7$^{*}$ & +3.7$^{*}$ / +2.2$^{*}$ & +5.1$^{*}$ / +3.5$^{*}$ & +1.9$^{*}$ / +0.9$^{*}$ & +2.0$^{*}$ / +0.8$^{*}$ & +2.4$^{*}$ / +1.9$^{*}$ \\
all four & $-$20.8$^{*}$ / $-$26.2$^{*}$ & $-$2.7 / $-$23.0$^{*}$ & $-$7.5$^{*}$ / $-$22.3$^{*}$ & $-$14.6$^{*}$ / $-$24.3$^{*}$ & $-$13.5$^{*}$ / $-$23.8$^{*}$ & $-$16.1$^{*}$ / $-$32.2$^{*}$ \\
\midrule
\multicolumn{7}{l}{\textit{High-volume arm (50 series)}} \\
none & 71.6 / 63.9 & 73.2 / 67.6 & 53.2 / 50.6 & 66.6 / 62.7 & 54.2 / 51.0 & 62.4 / 58.7 \\
G1 min.\ volume & 0.0 / 0.0 & 0.0 / 0.0 & 0.0 / 0.0 & 0.0 / 0.0 & 0.0 / 0.0 & 0.0 / 0.0 \\
G2 drop-only & $-$20.4$^{*}$ / $-$25.4$^{*}$ & $-$2.5 / $-$28.4$^{*}$ & $-$11.7$^{*}$ / $-$19.9$^{*}$ & $-$21.5$^{*}$ / $-$25.9$^{*}$ & $-$15.8$^{*}$ / $-$22.5$^{*}$ & $-$10.3$^{*}$ / $-$20.0$^{*}$ \\
G3 opposite dir. & $-$2.2$^{*}$ / $-$2.6$^{*}$ & $-$1.9$^{*}$ / $-$4.6$^{*}$ & +2.2$^{*}$ / +1.2 & $-$2.2$^{*}$ / $-$2.5$^{*}$ & $-$1.1$^{*}$ / $-$1.6$^{*}$ & +2.4$^{*}$ / +1.8$^{*}$ \\
G4 cooldown & +0.6 / +0.8 & +1.8$^{*}$ / $-$0.2 & +9.6$^{*}$ / +8.2$^{*}$ & +3.0$^{*}$ / +2.7$^{*}$ & +8.7$^{*}$ / +7.5$^{*}$ & +7.9$^{*}$ / +6.9$^{*}$ \\
value \{G1,G2\} & $-$20.4$^{*}$ / $-$25.4$^{*}$ & $-$2.5 / $-$28.4$^{*}$ & $-$11.7$^{*}$ / $-$19.9$^{*}$ & $-$21.5$^{*}$ / $-$25.9$^{*}$ & $-$15.8$^{*}$ / $-$22.5$^{*}$ & $-$10.3$^{*}$ / $-$20.0$^{*}$ \\
time \{G3,G4\} & $-$1.3 / $-$1.3 & $-$0.1 / $-$2.9$^{*}$ & +8.4$^{*}$ / +7.0$^{*}$ & +1.2 / +0.9 & +7.5$^{*}$ / +6.1$^{*}$ & +7.2$^{*}$ / +5.9$^{*}$ \\
all four & $-$19.0$^{*}$ / $-$24.9$^{*}$ & $-$2.2 / $-$29.1$^{*}$ & +2.0 / $-$13.1$^{*}$ & $-$20.1$^{*}$ / $-$25.9$^{*}$ & $-$1.1 / $-$14.7$^{*}$ & $-$8.9$^{*}$ / $-$19.8$^{*}$ \\
\bottomrule
\end{tabular}
}
\end{table}

\paragraph{Cooldown gains depend on volume and calibration (RQ1).}
Table~\ref{tab:gates} shows the main result. Under the primary rule, K1 passes in \V{k1.pre.n} cells, all with G4. On high-volume series the cooldown raises recall by \V{pre.high.poisson.G4.B3.gain}\pp{} [\V{pre.high.poisson.G4.B3.lo}, \V{pre.high.poisson.G4.B3.hi}] for the Poisson band, \V{pre.high.c_chart.G4.B3.gain}\pp{} for the $c$-chart and \V{pre.high.cusum.G4.B3.gain}\pp{} for the CUSUM. These gains also exceed five points under direction-aware matching (\V{dir.high.poisson.G4.B3.gain}, \V{dir.high.c_chart.G4.B3.gain} and \V{dir.high.cusum.G4.B3.gain}\pp). On low-count series the only K1 pass is the Poisson band, \V{pre.low.poisson.G4.B3.gain}\pp{} [\V{pre.low.poisson.G4.B3.lo}, \V{pre.low.poisson.G4.B3.hi}], and it does \emph{not} survive the direction-aware rule (\V{dir.low.poisson.G4.B3.gain}\pp{} [\V{dir.low.poisson.G4.B3.lo}, \V{dir.low.poisson.G4.B3.hi}]).

\begin{table}[tbp]
\centering
\caption{Post-hoc cooldown gains over no gates at $B=3$ in percentage points. The first two estimates use primary matching with 60 and 600 quantiles. Signed matching requires the correct direction. The final column gives the central 95\% range after resampling stores and recalibrating on the original grid under primary matching.}
\label{tab:grid}
\small\resizebox{\linewidth}{!}{\begin{tabular}{llrrrr}
\toprule
Arm & Detector & 60 & 600 & Signed, 600 & Store interval, 60 \\
\midrule
Low & Poisson & 5.45 & 3.86 & 2.65 & [2.09, 5.74] \\
Low & $c$-chart & 1.98 & 2.78 & 1.29 & [1.76, 5.78] \\
Low & Rolling $z$ & $-$0.74 & 1.31 & 0.29 & [$-$0.84, 2.98] \\
\midrule
High & Poisson & 9.60 & 9.95 & 8.55 & [2.05, 14.32] \\
High & $c$-chart & 8.70 & 9.50 & 8.05 & [2.24, 12.87] \\
High & Rolling $z$ & 0.55 & 0.95 & 1.15 & [$-$0.32, 4.89] \\
\bottomrule
\end{tabular}
}
\end{table}

The low-count Poisson result also depends on grid spacing (Table~\ref{tab:grid}). With 60 quantiles the baseline and cooldown used \V{rate.low.none.60} and \V{rate.low.G4.60} alerts per 100 days. With 600 quantiles the rates were \V{rate.low.none.600} and \V{rate.low.G4.600}. The gain fell to \V{fine.low.gain_pp}\pp{} [\V{fine.low.lo_pp}, \V{fine.low.hi_pp}]. The high-volume Poisson gain remained \V{fine.high.gain_pp}\pp. Both high-volume Poisson and $c$-chart gains exceed five points on both grids. Resampling entire stores and recalibrating gives wider intervals for both detectors, extending below five points.

For the mixed fault set, G2 changes recall by \V{range.pre.low.G2.B3.max} to \V{range.pre.low.G2.B3.min}\pp{} on low-count series under the primary rule, and by \V{range.dir.low.G2.B3.max} to \V{range.dir.low.G2.B3.min}\pp{} under the direction-aware rule. On high-volume series the figures are \V{range.pre.high.G2.B3.max} to \V{range.pre.high.G2.B3.min} and \V{range.dir.high.G2.B3.max} to \V{range.dir.high.G2.B3.min}\pp. The effect of G1 ranges from \V{range.pre.low.G1.B3.max} to \V{range.pre.low.G1.B3.min}\pp{} on low-count series at $B=3$. At the tighter budget $B=1$ its sign flips for two detectors (Poisson \V{pre.low.poisson.G1.B1.gain}\pp, $c$-chart \V{pre.low.c_chart.G1.B1.gain}\pp): when the budget is small, silencing the noisiest near-zero days frees budget for the rest. The opposite-direction gate G3 has small effects either way.

\paragraph{Time and value filters (RQ2).}
Under primary matching the original inequality holds in \V{original.pre} of \V{h1.pre.of} pairs. Requiring positive time gains leaves \V{h1.pre.n}. Direction-aware matching gives \V{original.dir} and \V{h1.dir.n}, respectively. Every value gain is negative, so the inequality alone can hold when both filters lose recall. The time pair has the higher primary point estimate in \V{better.pre} pairs. For high-volume SARIMA its advantage is \V{direct.direct_pp}\pp{} [\V{direct.lo_pp}, \V{direct.hi_pp}]. This interval includes zero.

\paragraph{How recalibration affects recall.}
Filtering can allow a lower threshold under the same ceiling. On low-count series at $B=3$, the $c$-chart threshold is \V{k.low.c_chart.none.B3} with no gates, \V{k.low.c_chart.G4.B3} with the cooldown, \V{k.low.c_chart.G2.B3} with drop-only and \V{k.low.c_chart.all.B3} with all four gates; for the Poisson band the values are \V{k.low.poisson.none.B3}, \V{k.low.poisson.G4.B3}, \V{k.low.poisson.G2.B3} and \V{k.low.poisson.all.B3}. Cooldown can remove repeated signals and allow a lower threshold. Drop-only prevents any correct upward alert, regardless of the threshold.

The same calculation exposes a hard floor on low-count data. The most negative $c$-chart score on a day is that of a zero, $-\lambda_t/\sqrt{\max(\lambda_t,0.25)}$, which equals $-\sqrt{\lambda_t}$ for $\lambda_t \geq 0.25$. On the scored low-count days its median magnitude is \V{floor.median} and its 99th percentile is \V{floor.p99}, while the no-gate threshold is \V{k.low.c_chart.none.B3}. Even a zero reaches the threshold on only \V{floor.share}\% of days. A symmetric $c$-chart calibrated to $B=3$ therefore almost \emph{cannot} flag a drop on these series. Most alerts are upward. Under the direction-aware rule, the rolling $z$-score and the $c$-chart without gates detect at most \V{kind.dir.low.none.rolling_z.down.max}\% and \V{kind.dir.low.none.c_chart.down.max}\% of drops, outages and downward shifts.

\begin{table}[t]
\centering
\caption{Recall (\%) on low-count downward faults (drop, shift down, outage) at $B=3$, for each detector without gates, with drop-only and with all gates. Signed matching requires the correct direction. The drop-only comparison is exploratory.}
\label{tab:h3}
\small
% Generated by scripts/m5_paper_assets.py. Do not edit.
\begin{tabular}{lrrrrrr}
\toprule
 & \multicolumn{2}{c}{No gates} & \multicolumn{2}{c}{Drop-only} & \multicolumn{2}{c}{All four gates} \\
\cmidrule(lr){2-3}\cmidrule(lr){4-5}\cmidrule(lr){6-7}
Detector & Primary & Signed & Primary & Signed & Primary & Signed \\
\midrule
Rolling $z$ & 21.6 & 0.1 & 15.0 & 15.0 & 19.3 & 19.3 \\
SARIMA & 9.9 & 3.2 & 16.5 & 16.5 & 23.7 & 23.7 \\
Poisson & 17.0 & 4.6 & 20.6 & 20.6 & 26.9 & 26.9 \\
Neg.\ bin. & 18.9 & 4.0 & 21.1 & 21.1 & 24.3 & 24.3 \\
$c$-chart & 19.2 & 0.2 & 20.3 & 20.3 & 25.1 & 25.1 \\
CUSUM & 43.9 & 42.7 & 56.7 & 56.7 & 45.4 & 45.4 \\
\bottomrule
\end{tabular}

\end{table}

\paragraph{Count-aware accumulation recovers drops (RQ3).}
Table~\ref{tab:h3} supports H3. Without gates, the Poisson CUSUM detects \V{h3.pre.none.cusum.recall}\% of low-count downward faults under the primary rule, \V{h3.pre.none.diffmin} to \V{h3.pre.none.diffmax}\pp{} more than each single-day detector, with every confidence interval above zero. Under the direction-aware rule the gap widens: \V{h3.dir.none.cusum.recall}\% against \V{h3.dir.none.sdmin}--\V{h3.dir.none.sdmax}\% (differences \V{h3.dir.none.diffmin} to \V{h3.dir.none.diffmax}\pp). With all four gates, where every alert is a drop alert and the two rules coincide, the CUSUM still leads by \V{h3.pre.all.diffmin} to \V{h3.pre.all.diffmax}\pp. Accumulating evidence over several days escapes the one-day floor described above.

\paragraph{Monitoring decreases alone.}
For a downward-only objective, recalibrating after G2 increases direction-aware recall for all six detectors. CUSUM rises from \V{h3.dir.none.cusum.recall}\% to \V{h3.dir.G2.cusum.recall}\% and the Poisson band from \V{h3.dir.none.poisson.recall}\% to \V{h3.dir.G2.poisson.recall}\%. The overall loss from G2 reflects the inclusion of upward events.

\paragraph{Observable changes and duration.}
In \V{inj.same} of \V{inj.low} low-count windows (\V{inj.share}\%), the injection left every count unchanged. This occurred in \V{inj.highsame} high-volume windows. The primary analysis retains every assigned fault. Restricting to observable changes selects more visible events. On changed downward faults in the low-count arm, ungated direction-aware recall is \V{changed.cusum}\% for CUSUM and at most \V{changed.best}\% for the single-day detectors. Pooling all assigned low-count downward faults by type and duration, CUSUM detects \V{duration.drop}\% of one-day drops, \V{duration.outage}\% of one-day outages and \V{duration.shift_down}\% of 28-day downward shifts with the correct direction.

\paragraph{The matching rule matters.}
Under the primary rule, the drop-only gate still ``detects'' \V{artefact.low.G2.shiftup.min}--\V{artefact.low.G2.shiftup.max}\% of low-count upward shifts, although it removes every upward alert. Among these credited detections, the first alert came after the shift ended in \V{recovery.cusum}\% of CUSUM cases and \V{recovery.sarima}\% of SARIMA cases. The remainder first signalled during the shift. A return to baseline could explain some late alerts, but timing alone does not establish the cause.

\begin{figure}[t]
\centering
\includegraphics[width=\linewidth]{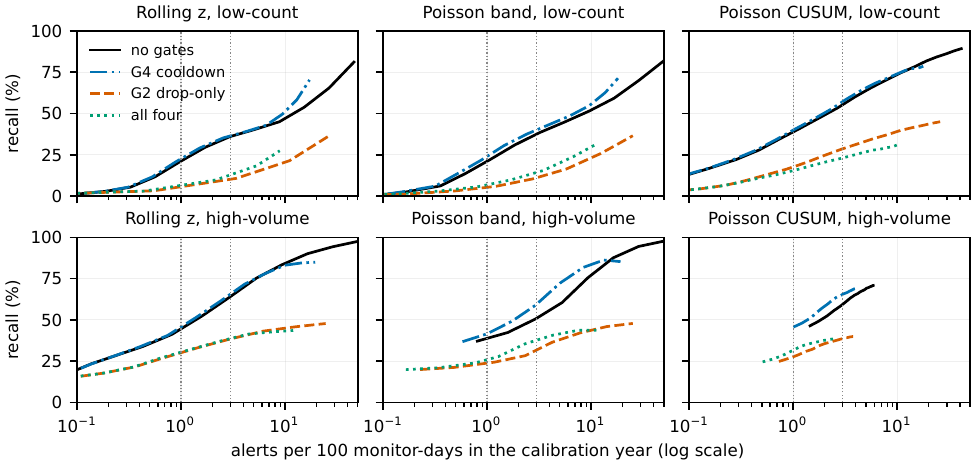}
\caption{Direction-aware recall against the calibration alert rate. The dotted vertical lines mark $B=1$ and $B=3$. Curves connect sampled thresholds on a logarithmic horizontal axis. The ordering changes with alert rate, particularly for high-volume rolling $z$ and Poisson.}
\label{fig:frontier}
\end{figure}

\paragraph{Threshold sweep and detection delay.}
We sampled every third score threshold and every fourth CUSUM threshold (\V{frontier.points} operating points across the full experiment). Figure~\ref{fig:frontier} shows selected configurations. High-volume rolling $z$ without gates achieved \V{frontier.none.recall}\% direction-aware recall at \V{frontier.none.rate} alerts per 100 days. Even at its highest sampled rate of \V{frontier.G4.rate}, cooldown reached only \V{frontier.G4.recall}\%. Among detected low-count faults, the median delay rises from \V{delay.low.none.min}--\V{delay.low.none.max} days without gates to \V{delay.low.all.min}--\V{delay.low.all.max} days with all four gates. These medians compare different sets of detections. Test rates can exceed calibration ceilings. High-volume SARIMA without gates reached \V{tfr.high.sarima.none.B3} false alerts per 100 days at $B=3$.

\begin{table}[t]
\centering
\caption{GA4 case study: alerts per 100 segment-days over \V{ga4.scored} scored days, using thresholds calibrated on M5 for $B=3$ (SARIMA not run; no faults planted). The target on M5 was 3.}
\label{tab:ga4}
\small
% Generated by scripts/m5_paper_assets.py. Do not edit.
\begin{tabular}{lrrrrr}
\toprule
Configuration & Rolling $z$ & Poisson & Neg.\ bin. & $c$-chart & CUSUM \\
\midrule
\multicolumn{6}{l}{\textit{Low-count segments (451)}} \\
none & 4.8 & 12.9 & 4.3 & 9.0 & 12.6 \\
G2 drop-only & 0.4 & 15.8 & 1.9 & 15.6 & 13.2 \\
G4 cooldown & 4.1 & 8.9 & 4.2 & 7.1 & 8.9 \\
all four & 0.5 & 9.6 & 2.3 & 9.1 & 9.0 \\
\midrule
\multicolumn{6}{l}{\textit{High-volume segments (61)}} \\
none & 3.4 & 13.2 & 2.1 & 11.7 & 30.2 \\
G2 drop-only & 1.2 & 13.5 & 2.8 & 10.2 & 29.9 \\
G4 cooldown & 3.1 & 10.7 & 1.9 & 10.3 & 17.1 \\
all four & 1.0 & 9.6 & 1.9 & 8.4 & 14.3 \\
\bottomrule
\end{tabular}

\end{table}

\paragraph{Alert volume on GA4.}
We applied the M5-calibrated thresholds, unchanged, to \V{ga4.low_count.n} low-count and \V{ga4.high_volume.n} high-volume GA4 segments (Table~\ref{tab:ga4}; daily series in Appendix~\ref{app:ga4}). With only 92 days of data, the first 28 days serve as warm-up, weekday multipliers use the available history and SARIMA is dropped. Without gates, low-count segments receive \V{ga4.low_count.none.B3.ratemin}--\V{ga4.low_count.none.B3.ratemax} alerts per 100 segment-days and high-volume segments \V{ga4.high_volume.none.B3.ratemin}--\V{ga4.high_volume.none.B3.ratemax}, against a target of 3. Gate effects also depend on the data: on low-count segments, drop-only \emph{raises} alert counts for the Poisson band (\V{ga4.low_count.poisson.none.B3.rate} to \V{ga4.low_count.poisson.G2.B3.rate}) and the $c$-chart (\V{ga4.low_count.c_chart.none.B3.rate} to \V{ga4.low_count.c_chart.G2.B3.rate}), because its M5 threshold is low, but cuts them for the rolling $z$-score (\V{ga4.low_count.rolling_z.none.B3.rate} to \V{ga4.low_count.rolling_z.G2.B3.rate}). The cooldown reduces alerts for every detector. Drop-only alerts cluster in the Christmas--New Year fortnight, which holds \V{ga4.holdays}\% of scored days but \V{ga4.low_count.G2.B3.holmin}--\V{ga4.low_count.G2.B3.holmax}\% (low-count) and \V{ga4.high_volume.G2.B3.holmin}--\V{ga4.high_volume.G2.B3.holmax}\% (high-volume) of drop-only alerts. The segments lack incident labels and have shorter histories than M5. We can measure alert volume but cannot infer false-alert rates, detection quality or general transfer failure.

% ======================================================================
\section{Limitations}
\label{sec:limitations}

M5 retail sales provide one benchmark family. We used the full window, including test-year activity, to select series. These retrospective estimates may change in prospective monitoring. Stores share calendar effects and departments may be correlated. The store check uses only \V{stores.low} low-count and \V{stores.high} high-volume store clusters, so its intervals are descriptive. It holds the candidate grid and calendar fixed.

Synthetic increases use Poisson additions and may favour count models. Real incidents may have different durations or severities. The two-day tolerance, gate settings, fixed SARIMA fit and CUSUM shift were held constant. Detection credit depends on the matching rule. The revised sensitivity checks reuse the same series and cannot substitute for external validation.
% ======================================================================
\section{Conclusion}

Cooldown improved recall most consistently on high-volume series. The low-count result was sensitive to threshold spacing and matching. Teams monitoring both directions should account for the upward faults lost under a drop-only policy. Teams monitoring decreases alone may benefit from that same filter after recalibration. For low counts, CUSUM was effective for sustained decreases but missed most single-day drops and outages. Reports should identify the target fault mix, the achieved calibration rates and whether detections require a matching direction.

% ======================================================================
\section*{Reproducibility statement}

The \href{https://github.com/awaisakram64/paper-gates}{original repository} contains the code and analysis plan. The revised supplement includes scripts for the sensitivity tables and the paired tests. We used \V{meta.seeds} fault seeds, fixed sampling seeds, Python \V{meta.python}, NumPy \V{meta.numpy}, pandas \V{meta.pandas}, SciPy \V{meta.scipy} and statsmodels \V{meta.statsmodels}. The GA4 case study uses daily aggregates. The earlier preprint is on \href{https://doi.org/10.5281/zenodo.25491591}{Zenodo (record 25491591)}.

\section*{Acknowledgements}
We thank colleagues at Bahria University for their support. This work was done independently of the first author's employment, with the employer's permission, and uses no employer or client code, data or systems. The authors used Claude (Anthropic) in the original work and OpenAI Codex in the revision for code, analysis and manuscript preparation. The authors are responsible for the content.

\bibliographystyle{plainnat}
\bibliography{refs}

\appendix
\section{GA4 daily alerts}
\label{app:ga4}

\begin{figure}[htbp]
\centering
\includegraphics[width=\linewidth]{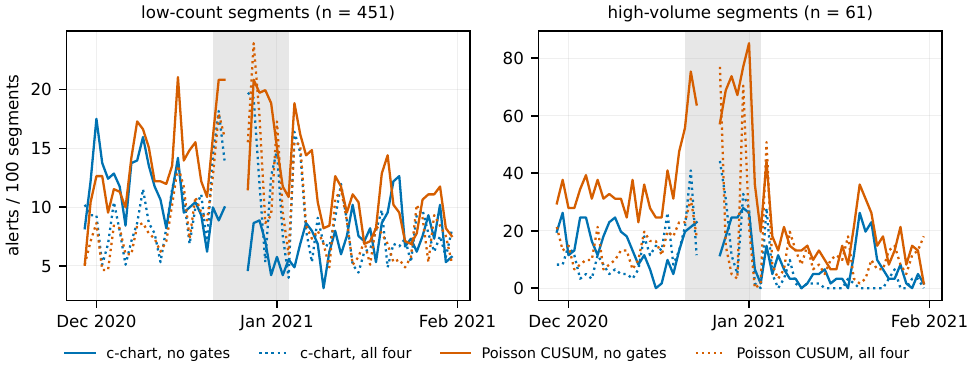}
\caption{Daily alerts per 100 GA4 segments with M5 thresholds for $B=3$. Shaded: the Christmas--New Year fortnight (21 December to 3 January). Gaps: masked days (24--26 December).}
\label{fig:ga4}
\end{figure}

\section{Full results with confidence intervals}
\label{app:tables}

Each cell gives the recall gain over no gates in percentage points with its 95\% bootstrap interval; the \emph{none} row gives recall in \%. $^{*}$: Holm-adjusted $p<0.05$.

\begin{table}[htbp]\centering\caption{Primary matching, low-count arm, $B=3$.}\scriptsize\resizebox{\linewidth}{!}{% Generated by scripts/m5_paper_assets.py. Do not edit.
\begin{tabular}{lcccccc}
\toprule
Config. & Rolling $z$ & SARIMA & Poisson & Neg.\ bin. & $c$-chart & CUSUM \\
\midrule
none & 46.8 & 38.7 & 42.2 & 44.3 & 46.0 & 56.3 \\[2pt]
G1 & $-$10.3$^{*}$ & $-$2.4$^{*}$ & $-$5.6$^{*}$ & $-$7.6$^{*}$ & $-$8.8$^{*}$ & $-$7.3$^{*}$ \\[-2pt]
 & {\tiny [$-$12.1, $-$8.6]} & {\tiny [$-$3.5, $-$1.4]} & {\tiny [$-$6.9, $-$4.3]} & {\tiny [$-$9.2, $-$5.9]} & {\tiny [$-$10.4, $-$7.3]} & {\tiny [$-$8.7, $-$5.9]} \\[2pt]
G2 & $-$24.7$^{*}$ & $-$8.9$^{*}$ & $-$14.6$^{*}$ & $-$17.8$^{*}$ & $-$18.8$^{*}$ & $-$13.3$^{*}$ \\[-2pt]
 & {\tiny [$-$26.7, $-$22.4]} & {\tiny [$-$11.0, $-$6.7]} & {\tiny [$-$16.7, $-$12.7]} & {\tiny [$-$19.8, $-$15.7]} & {\tiny [$-$21.6, $-$16.1]} & {\tiny [$-$14.4, $-$12.1]} \\[2pt]
G3 & 0.0 & +1.8$^{*}$ & +2.9$^{*}$ & $-$0.3$^{*}$ & 0.0 & +0.9$^{*}$ \\[-2pt]
 & {\tiny [0.0, 0.0]} & {\tiny [+1.4, +2.2]} & {\tiny [+2.5, +3.3]} & {\tiny [$-$0.4, $-$0.1]} & {\tiny [0.0, 0.0]} & {\tiny [+0.4, +1.4]} \\[2pt]
G4 & $-$0.7$^{*}$ & +3.8$^{*}$ & +5.5$^{*}$ & +2.1$^{*}$ & +2.0$^{*}$ & +1.2$^{*}$ \\[-2pt]
 & {\tiny [$-$1.0, $-$0.5]} & {\tiny [+3.2, +4.4]} & {\tiny [+4.8, +6.1]} & {\tiny [+1.6, +2.5]} & {\tiny [+1.5, +2.4]} & {\tiny [+0.7, +1.7]} \\[2pt]
all & $-$20.8$^{*}$ & $-$2.7 & $-$7.5$^{*}$ & $-$14.6$^{*}$ & $-$13.5$^{*}$ & $-$16.1$^{*}$ \\[-2pt]
 & {\tiny [$-$22.9, $-$18.5]} & {\tiny [$-$5.0, $-$0.3]} & {\tiny [$-$9.6, $-$5.4]} & {\tiny [$-$16.7, $-$12.3]} & {\tiny [$-$16.3, $-$10.8]} & {\tiny [$-$17.5, $-$14.5]} \\[2pt]
all-G1 & $-$20.7$^{*}$ & $-$6.0$^{*}$ & $-$7.5$^{*}$ & $-$14.6$^{*}$ & $-$13.5$^{*}$ & $-$10.1$^{*}$ \\[-2pt]
 & {\tiny [$-$22.8, $-$18.3]} & {\tiny [$-$8.3, $-$3.9]} & {\tiny [$-$9.6, $-$5.4]} & {\tiny [$-$16.7, $-$12.3]} & {\tiny [$-$16.3, $-$10.8]} & {\tiny [$-$11.3, $-$8.9]} \\[2pt]
all-G2 & $-$9.3$^{*}$ & $-$0.4 & $-$1.4 & $-$4.9$^{*}$ & $-$7.7$^{*}$ & $-$5.0$^{*}$ \\[-2pt]
 & {\tiny [$-$11.1, $-$7.5]} & {\tiny [$-$1.6, +0.8]} & {\tiny [$-$3.0, 0.0]} & {\tiny [$-$6.5, $-$3.1]} & {\tiny [$-$9.3, $-$6.2]} & {\tiny [$-$6.2, $-$3.7]} \\[2pt]
all-G3 & $-$20.8$^{*}$ & $-$2.7 & $-$7.5$^{*}$ & $-$14.6$^{*}$ & $-$13.5$^{*}$ & $-$16.1$^{*}$ \\[-2pt]
 & {\tiny [$-$22.9, $-$18.5]} & {\tiny [$-$5.0, $-$0.3]} & {\tiny [$-$9.6, $-$5.4]} & {\tiny [$-$16.7, $-$12.3]} & {\tiny [$-$16.3, $-$10.8]} & {\tiny [$-$17.5, $-$14.5]} \\[2pt]
all-G4 & $-$24.7$^{*}$ & $-$9.5$^{*}$ & $-$14.6$^{*}$ & $-$17.8$^{*}$ & $-$18.8$^{*}$ & $-$18.4$^{*}$ \\[-2pt]
 & {\tiny [$-$26.8, $-$22.5]} & {\tiny [$-$11.7, $-$7.4]} & {\tiny [$-$16.7, $-$12.7]} & {\tiny [$-$19.8, $-$15.7]} & {\tiny [$-$21.6, $-$16.1]} & {\tiny [$-$19.9, $-$16.9]} \\[2pt]
value & $-$24.7$^{*}$ & $-$9.5$^{*}$ & $-$14.6$^{*}$ & $-$17.8$^{*}$ & $-$18.8$^{*}$ & $-$18.4$^{*}$ \\[-2pt]
 & {\tiny [$-$26.8, $-$22.5]} & {\tiny [$-$11.7, $-$7.4]} & {\tiny [$-$16.7, $-$12.7]} & {\tiny [$-$19.8, $-$15.7]} & {\tiny [$-$21.6, $-$16.1]} & {\tiny [$-$19.9, $-$16.9]} \\[2pt]
time & $-$0.7$^{*}$ & +3.7$^{*}$ & +5.1$^{*}$ & +1.9$^{*}$ & +2.0$^{*}$ & +2.4$^{*}$ \\[-2pt]
 & {\tiny [$-$1.0, $-$0.5]} & {\tiny [+3.1, +4.2]} & {\tiny [+4.5, +5.8]} & {\tiny [+1.4, +2.3]} & {\tiny [+1.5, +2.4]} & {\tiny [+1.8, +3.1]} \\[2pt]
\bottomrule
\end{tabular}
}\end{table}
\begin{table}[htbp]\centering\caption{Primary matching, high-volume arm, $B=3$.}\scriptsize\resizebox{\linewidth}{!}{% Generated by scripts/m5_paper_assets.py. Do not edit.
\begin{tabular}{lcccccc}
\toprule
Config. & Rolling $z$ & SARIMA & Poisson & Neg.\ bin. & $c$-chart & CUSUM \\
\midrule
none & 71.6 & 73.2 & 53.2 & 66.6 & 54.2 & 62.4 \\[2pt]
G1 & 0.0 & 0.0 & 0.0 & 0.0 & 0.0 & 0.0 \\[-2pt]
 & {\tiny [0.0, 0.0]} & {\tiny [0.0, 0.0]} & {\tiny [0.0, 0.0]} & {\tiny [0.0, 0.0]} & {\tiny [0.0, 0.0]} & {\tiny [0.0, 0.0]} \\[2pt]
G2 & $-$20.4$^{*}$ & $-$2.5 & $-$11.7$^{*}$ & $-$21.5$^{*}$ & $-$15.8$^{*}$ & $-$10.3$^{*}$ \\[-2pt]
 & {\tiny [$-$23.1, $-$17.7]} & {\tiny [$-$5.6, +0.6]} & {\tiny [$-$14.3, $-$9.3]} & {\tiny [$-$24.2, $-$18.7]} & {\tiny [$-$18.0, $-$13.7]} & {\tiny [$-$13.1, $-$7.2]} \\[2pt]
G3 & $-$2.2$^{*}$ & $-$1.9$^{*}$ & +2.2$^{*}$ & $-$2.2$^{*}$ & $-$1.1$^{*}$ & +2.4$^{*}$ \\[-2pt]
 & {\tiny [$-$2.9, $-$1.6]} & {\tiny [$-$2.4, $-$1.4]} & {\tiny [+1.0, +3.2]} & {\tiny [$-$2.9, $-$1.6]} & {\tiny [$-$1.6, $-$0.6]} & {\tiny [+1.1, +3.7]} \\[2pt]
G4 & +0.6 & +1.8$^{*}$ & +9.6$^{*}$ & +3.0$^{*}$ & +8.7$^{*}$ & +7.9$^{*}$ \\[-2pt]
 & {\tiny [$-$0.4, +1.5]} & {\tiny [+0.6, +2.9]} & {\tiny [+7.0, +12.0]} & {\tiny [+1.9, +4.1]} & {\tiny [+6.2, +11.0]} & {\tiny [+5.8, +10.0]} \\[2pt]
all & $-$19.0$^{*}$ & $-$2.2 & +2.0 & $-$20.1$^{*}$ & $-$1.1 & $-$8.9$^{*}$ \\[-2pt]
 & {\tiny [$-$22.0, $-$16.1]} & {\tiny [$-$5.4, +1.0]} & {\tiny [$-$1.0, +4.7]} & {\tiny [$-$23.0, $-$17.2]} & {\tiny [$-$3.8, +1.6]} & {\tiny [$-$11.9, $-$5.5]} \\[2pt]
all-G1 & $-$19.0$^{*}$ & $-$2.2 & +2.0 & $-$20.1$^{*}$ & $-$1.1 & $-$8.9$^{*}$ \\[-2pt]
 & {\tiny [$-$22.0, $-$16.1]} & {\tiny [$-$5.4, +1.0]} & {\tiny [$-$1.0, +4.7]} & {\tiny [$-$23.0, $-$17.2]} & {\tiny [$-$3.8, +1.6]} & {\tiny [$-$11.9, $-$5.5]} \\[2pt]
all-G2 & $-$1.3 & $-$0.1 & +8.4$^{*}$ & +1.2 & +7.5$^{*}$ & +7.2$^{*}$ \\[-2pt]
 & {\tiny [$-$2.4, $-$0.2]} & {\tiny [$-$1.3, +1.2]} & {\tiny [+5.6, +10.9]} & {\tiny [+0.1, +2.4]} & {\tiny [+4.9, +10.0]} & {\tiny [+5.0, +9.5]} \\[2pt]
all-G3 & $-$19.0$^{*}$ & $-$2.2 & +2.0 & $-$20.1$^{*}$ & $-$1.1 & $-$8.9$^{*}$ \\[-2pt]
 & {\tiny [$-$22.0, $-$16.1]} & {\tiny [$-$5.4, +1.0]} & {\tiny [$-$1.0, +4.7]} & {\tiny [$-$23.0, $-$17.2]} & {\tiny [$-$3.8, +1.6]} & {\tiny [$-$11.9, $-$5.5]} \\[2pt]
all-G4 & $-$20.4$^{*}$ & $-$2.5 & $-$11.7$^{*}$ & $-$21.5$^{*}$ & $-$15.8$^{*}$ & $-$10.3$^{*}$ \\[-2pt]
 & {\tiny [$-$23.1, $-$17.7]} & {\tiny [$-$5.6, +0.6]} & {\tiny [$-$14.3, $-$9.3]} & {\tiny [$-$24.2, $-$18.7]} & {\tiny [$-$18.0, $-$13.7]} & {\tiny [$-$13.1, $-$7.2]} \\[2pt]
value & $-$20.4$^{*}$ & $-$2.5 & $-$11.7$^{*}$ & $-$21.5$^{*}$ & $-$15.8$^{*}$ & $-$10.3$^{*}$ \\[-2pt]
 & {\tiny [$-$23.1, $-$17.7]} & {\tiny [$-$5.6, +0.6]} & {\tiny [$-$14.3, $-$9.3]} & {\tiny [$-$24.2, $-$18.7]} & {\tiny [$-$18.0, $-$13.7]} & {\tiny [$-$13.1, $-$7.2]} \\[2pt]
time & $-$1.3 & $-$0.1 & +8.4$^{*}$ & +1.2 & +7.5$^{*}$ & +7.2$^{*}$ \\[-2pt]
 & {\tiny [$-$2.4, $-$0.2]} & {\tiny [$-$1.3, +1.2]} & {\tiny [+5.6, +10.9]} & {\tiny [+0.1, +2.4]} & {\tiny [+4.9, +10.0]} & {\tiny [+5.0, +9.5]} \\[2pt]
\bottomrule
\end{tabular}
}\end{table}
\begin{table}[htbp]\centering\caption{Direction-aware matching, low-count arm, $B=3$.}\scriptsize\resizebox{\linewidth}{!}{% Generated by scripts/m5_paper_assets.py. Do not edit.
\begin{tabular}{lcccccc}
\toprule
Config. & Rolling $z$ & SARIMA & Poisson & Neg.\ bin. & $c$-chart & CUSUM \\
\midrule
none & 36.0 & 35.1 & 35.9 & 36.5 & 36.4 & 54.9 \\[2pt]
G1 & $-$2.6$^{*}$ & $-$0.9 & $-$1.5$^{*}$ & $-$2.1$^{*}$ & $-$2.7$^{*}$ & $-$6.9$^{*}$ \\[-2pt]
 & {\tiny [$-$4.1, $-$1.2]} & {\tiny [$-$1.8, +0.1]} & {\tiny [$-$2.7, $-$0.3]} & {\tiny [$-$3.4, $-$0.7]} & {\tiny [$-$4.0, $-$1.5]} & {\tiny [$-$8.3, $-$5.6]} \\[2pt]
G2 & $-$28.3$^{*}$ & $-$26.6$^{*}$ & $-$25.5$^{*}$ & $-$25.9$^{*}$ & $-$26.3$^{*}$ & $-$26.6$^{*}$ \\[-2pt]
 & {\tiny [$-$30.3, $-$26.2]} & {\tiny [$-$28.2, $-$24.9]} & {\tiny [$-$27.2, $-$23.9]} & {\tiny [$-$27.5, $-$24.2]} & {\tiny [$-$28.5, $-$24.1]} & {\tiny [$-$28.0, $-$24.9]} \\[2pt]
G3 & 0.0 & +1.1$^{*}$ & +1.9$^{*}$ & $-$0.3$^{*}$ & 0.0 & +0.4 \\[-2pt]
 & {\tiny [0.0, 0.0]} & {\tiny [+0.6, +1.6]} & {\tiny [+1.5, +2.3]} & {\tiny [$-$0.6, $-$0.2]} & {\tiny [0.0, 0.0]} & {\tiny [$-$0.2, +0.9]} \\[2pt]
G4 & $-$0.7$^{*}$ & +2.5$^{*}$ & +3.9$^{*}$ & +1.1$^{*}$ & +0.9$^{*}$ & +1.0$^{*}$ \\[-2pt]
 & {\tiny [$-$0.9, $-$0.5]} & {\tiny [+1.9, +3.1]} & {\tiny [+3.3, +4.5]} & {\tiny [+0.8, +1.5]} & {\tiny [+0.5, +1.2]} & {\tiny [+0.5, +1.4]} \\[2pt]
all & $-$26.2$^{*}$ & $-$23.0$^{*}$ & $-$22.3$^{*}$ & $-$24.3$^{*}$ & $-$23.8$^{*}$ & $-$32.2$^{*}$ \\[-2pt]
 & {\tiny [$-$28.2, $-$24.1]} & {\tiny [$-$24.7, $-$21.1]} & {\tiny [$-$24.1, $-$20.5]} & {\tiny [$-$26.0, $-$22.5]} & {\tiny [$-$26.1, $-$21.5]} & {\tiny [$-$33.6, $-$30.7]} \\[2pt]
all-G1 & $-$26.2$^{*}$ & $-$25.2$^{*}$ & $-$22.3$^{*}$ & $-$24.3$^{*}$ & $-$23.8$^{*}$ & $-$25.0$^{*}$ \\[-2pt]
 & {\tiny [$-$28.2, $-$24.0]} & {\tiny [$-$26.9, $-$23.5]} & {\tiny [$-$24.1, $-$20.5]} & {\tiny [$-$26.0, $-$22.5]} & {\tiny [$-$26.1, $-$21.5]} & {\tiny [$-$26.6, $-$23.3]} \\[2pt]
all-G2 & $-$2.2$^{*}$ & $-$0.1 & +2.0$^{*}$ & 0.0 & $-$1.9$^{*}$ & $-$5.4$^{*}$ \\[-2pt]
 & {\tiny [$-$3.6, $-$0.7]} & {\tiny [$-$1.2, +1.1]} & {\tiny [+0.6, +3.3]} & {\tiny [$-$1.4, +1.3]} & {\tiny [$-$3.1, $-$0.7]} & {\tiny [$-$6.6, $-$4.1]} \\[2pt]
all-G3 & $-$26.2$^{*}$ & $-$23.0$^{*}$ & $-$22.3$^{*}$ & $-$24.3$^{*}$ & $-$23.8$^{*}$ & $-$32.2$^{*}$ \\[-2pt]
 & {\tiny [$-$28.2, $-$24.1]} & {\tiny [$-$24.7, $-$21.1]} & {\tiny [$-$24.1, $-$20.5]} & {\tiny [$-$26.0, $-$22.5]} & {\tiny [$-$26.1, $-$21.5]} & {\tiny [$-$33.6, $-$30.7]} \\[2pt]
all-G4 & $-$28.4$^{*}$ & $-$27.0$^{*}$ & $-$25.5$^{*}$ & $-$25.9$^{*}$ & $-$26.3$^{*}$ & $-$32.7$^{*}$ \\[-2pt]
 & {\tiny [$-$30.3, $-$26.2]} & {\tiny [$-$28.6, $-$25.2]} & {\tiny [$-$27.2, $-$23.9]} & {\tiny [$-$27.5, $-$24.2]} & {\tiny [$-$28.5, $-$24.1]} & {\tiny [$-$34.1, $-$31.4]} \\[2pt]
value & $-$28.4$^{*}$ & $-$27.0$^{*}$ & $-$25.5$^{*}$ & $-$25.9$^{*}$ & $-$26.3$^{*}$ & $-$32.7$^{*}$ \\[-2pt]
 & {\tiny [$-$30.3, $-$26.2]} & {\tiny [$-$28.6, $-$25.2]} & {\tiny [$-$27.2, $-$23.9]} & {\tiny [$-$27.5, $-$24.2]} & {\tiny [$-$28.5, $-$24.1]} & {\tiny [$-$34.1, $-$31.4]} \\[2pt]
time & $-$0.7$^{*}$ & +2.2$^{*}$ & +3.5$^{*}$ & +0.9$^{*}$ & +0.8$^{*}$ & +1.9$^{*}$ \\[-2pt]
 & {\tiny [$-$1.0, $-$0.5]} & {\tiny [+1.5, +2.8]} & {\tiny [+2.9, +4.1]} & {\tiny [+0.4, +1.3]} & {\tiny [+0.5, +1.2]} & {\tiny [+1.2, +2.6]} \\[2pt]
\bottomrule
\end{tabular}
}\end{table}
\begin{table}[htbp]\centering\caption{Direction-aware matching, high-volume arm, $B=3$.}\scriptsize\resizebox{\linewidth}{!}{% Generated by scripts/m5_paper_assets.py. Do not edit.
\begin{tabular}{lcccccc}
\toprule
Config. & Rolling $z$ & SARIMA & Poisson & Neg.\ bin. & $c$-chart & CUSUM \\
\midrule
none & 63.9 & 67.6 & 50.6 & 62.7 & 51.0 & 58.7 \\[2pt]
G1 & 0.0 & 0.0 & 0.0 & 0.0 & 0.0 & 0.0 \\[-2pt]
 & {\tiny [0.0, 0.0]} & {\tiny [0.0, 0.0]} & {\tiny [0.0, 0.0]} & {\tiny [0.0, 0.0]} & {\tiny [0.0, 0.0]} & {\tiny [0.0, 0.0]} \\[2pt]
G2 & $-$25.4$^{*}$ & $-$28.4$^{*}$ & $-$19.9$^{*}$ & $-$25.9$^{*}$ & $-$22.5$^{*}$ & $-$20.0$^{*}$ \\[-2pt]
 & {\tiny [$-$28.4, $-$22.5]} & {\tiny [$-$32.1, $-$24.6]} & {\tiny [$-$23.1, $-$17.0]} & {\tiny [$-$29.1, $-$22.8]} & {\tiny [$-$25.3, $-$19.9]} & {\tiny [$-$22.9, $-$17.0]} \\[2pt]
G3 & $-$2.6$^{*}$ & $-$4.6$^{*}$ & +1.2 & $-$2.5$^{*}$ & $-$1.6$^{*}$ & +1.8$^{*}$ \\[-2pt]
 & {\tiny [$-$3.3, $-$1.9]} & {\tiny [$-$6.2, $-$3.3]} & {\tiny [$-$0.3, +2.6]} & {\tiny [$-$3.2, $-$1.8]} & {\tiny [$-$2.4, $-$0.8]} & {\tiny [+0.6, +3.2]} \\[2pt]
G4 & +0.8 & $-$0.2 & +8.2$^{*}$ & +2.7$^{*}$ & +7.5$^{*}$ & +6.9$^{*}$ \\[-2pt]
 & {\tiny [$-$0.3, +1.8]} & {\tiny [$-$1.9, +1.3]} & {\tiny [+5.5, +10.9]} & {\tiny [+1.5, +3.8]} & {\tiny [+5.0, +10.0]} & {\tiny [+5.2, +8.9]} \\[2pt]
all & $-$24.9$^{*}$ & $-$29.1$^{*}$ & $-$13.1$^{*}$ & $-$25.9$^{*}$ & $-$14.7$^{*}$ & $-$19.8$^{*}$ \\[-2pt]
 & {\tiny [$-$28.1, $-$21.7]} & {\tiny [$-$33.3, $-$24.9]} & {\tiny [$-$17.2, $-$9.3]} & {\tiny [$-$29.2, $-$22.5]} & {\tiny [$-$18.6, $-$11.2]} & {\tiny [$-$22.8, $-$16.5]} \\[2pt]
all-G1 & $-$24.9$^{*}$ & $-$29.1$^{*}$ & $-$13.1$^{*}$ & $-$25.9$^{*}$ & $-$14.7$^{*}$ & $-$19.8$^{*}$ \\[-2pt]
 & {\tiny [$-$28.1, $-$21.7]} & {\tiny [$-$33.3, $-$24.9]} & {\tiny [$-$17.2, $-$9.3]} & {\tiny [$-$29.2, $-$22.5]} & {\tiny [$-$18.6, $-$11.2]} & {\tiny [$-$22.8, $-$16.5]} \\[2pt]
all-G2 & $-$1.3 & $-$2.9$^{*}$ & +7.0$^{*}$ & +0.9 & +6.1$^{*}$ & +5.9$^{*}$ \\[-2pt]
 & {\tiny [$-$2.4, $-$0.2]} & {\tiny [$-$4.8, $-$1.2]} & {\tiny [+4.1, +9.8]} & {\tiny [$-$0.5, +2.1]} & {\tiny [+3.5, +8.8]} & {\tiny [+3.8, +8.1]} \\[2pt]
all-G3 & $-$24.9$^{*}$ & $-$29.1$^{*}$ & $-$13.1$^{*}$ & $-$25.9$^{*}$ & $-$14.7$^{*}$ & $-$19.8$^{*}$ \\[-2pt]
 & {\tiny [$-$28.1, $-$21.7]} & {\tiny [$-$33.3, $-$24.9]} & {\tiny [$-$17.2, $-$9.3]} & {\tiny [$-$29.2, $-$22.5]} & {\tiny [$-$18.6, $-$11.2]} & {\tiny [$-$22.8, $-$16.5]} \\[2pt]
all-G4 & $-$25.4$^{*}$ & $-$28.4$^{*}$ & $-$19.9$^{*}$ & $-$25.9$^{*}$ & $-$22.5$^{*}$ & $-$20.0$^{*}$ \\[-2pt]
 & {\tiny [$-$28.4, $-$22.5]} & {\tiny [$-$32.1, $-$24.6]} & {\tiny [$-$23.1, $-$17.0]} & {\tiny [$-$29.1, $-$22.8]} & {\tiny [$-$25.3, $-$19.9]} & {\tiny [$-$22.9, $-$17.0]} \\[2pt]
value & $-$25.4$^{*}$ & $-$28.4$^{*}$ & $-$19.9$^{*}$ & $-$25.9$^{*}$ & $-$22.5$^{*}$ & $-$20.0$^{*}$ \\[-2pt]
 & {\tiny [$-$28.4, $-$22.5]} & {\tiny [$-$32.1, $-$24.6]} & {\tiny [$-$23.1, $-$17.0]} & {\tiny [$-$29.1, $-$22.8]} & {\tiny [$-$25.3, $-$19.9]} & {\tiny [$-$22.9, $-$17.0]} \\[2pt]
time & $-$1.3 & $-$2.9$^{*}$ & +7.0$^{*}$ & +0.9 & +6.1$^{*}$ & +5.9$^{*}$ \\[-2pt]
 & {\tiny [$-$2.4, $-$0.2]} & {\tiny [$-$4.8, $-$1.2]} & {\tiny [+4.1, +9.8]} & {\tiny [$-$0.5, +2.1]} & {\tiny [+3.5, +8.8]} & {\tiny [+3.8, +8.1]} \\[2pt]
\bottomrule
\end{tabular}
}\end{table}
\begin{table}[htbp]\centering\caption{Primary matching, low-count arm, $B=1$.}\scriptsize\resizebox{\linewidth}{!}{% Generated by scripts/m5_paper_assets.py. Do not edit.
\begin{tabular}{lcccccc}
\toprule
Config. & Rolling $z$ & SARIMA & Poisson & Neg.\ bin. & $c$-chart & CUSUM \\
\midrule
none & 25.9 & 26.3 & 21.9 & 25.5 & 25.5 & 38.2 \\[2pt]
G1 & +0.5 & +0.4 & +2.5$^{*}$ & +0.7 & +2.3$^{*}$ & $-$0.2 \\[-2pt]
 & {\tiny [$-$1.1, +2.1]} & {\tiny [$-$0.4, +1.1]} & {\tiny [+1.5, +3.4]} & {\tiny [$-$0.7, +2.1]} & {\tiny [+1.1, +3.5]} & {\tiny [$-$1.0, +0.6]} \\[2pt]
G2 & $-$12.5$^{*}$ & $-$8.4$^{*}$ & $-$6.3$^{*}$ & $-$10.8$^{*}$ & $-$13.3$^{*}$ & $-$14.4$^{*}$ \\[-2pt]
 & {\tiny [$-$14.0, $-$10.9]} & {\tiny [$-$10.2, $-$6.5]} & {\tiny [$-$7.8, $-$4.7]} & {\tiny [$-$12.6, $-$9.1]} & {\tiny [$-$14.7, $-$11.7]} & {\tiny [$-$15.6, $-$13.2]} \\[2pt]
G3 & 0.0 & +1.9$^{*}$ & 0.0 & $-$0.1 & 0.0 & +1.5$^{*}$ \\[-2pt]
 & {\tiny [0.0, 0.0]} & {\tiny [+1.4, +2.3]} & {\tiny [$-$0.1, 0.0]} & {\tiny [$-$0.1, 0.0]} & {\tiny [0.0, 0.0]} & {\tiny [+1.2, +1.9]} \\[2pt]
G4 & $-$0.2$^{*}$ & +4.0$^{*}$ & +3.1$^{*}$ & +2.6$^{*}$ & +3.0$^{*}$ & +1.6$^{*}$ \\[-2pt]
 & {\tiny [$-$0.3, $-$0.1]} & {\tiny [+3.5, +4.5]} & {\tiny [+2.6, +3.6]} & {\tiny [+2.2, +3.0]} & {\tiny [+2.5, +3.4]} & {\tiny [+1.3, +2.0]} \\[2pt]
all & $-$9.0$^{*}$ & $-$4.3$^{*}$ & $-$4.3$^{*}$ & $-$8.7$^{*}$ & $-$9.2$^{*}$ & $-$15.8$^{*}$ \\[-2pt]
 & {\tiny [$-$10.7, $-$7.1]} & {\tiny [$-$6.3, $-$2.2]} & {\tiny [$-$5.8, $-$2.7]} & {\tiny [$-$10.6, $-$7.0]} & {\tiny [$-$10.9, $-$7.5]} & {\tiny [$-$16.9, $-$14.8]} \\[2pt]
all-G1 & $-$9.0$^{*}$ & $-$6.6$^{*}$ & $-$4.3$^{*}$ & $-$8.7$^{*}$ & $-$9.2$^{*}$ & $-$14.5$^{*}$ \\[-2pt]
 & {\tiny [$-$10.7, $-$7.1]} & {\tiny [$-$8.5, $-$4.6]} & {\tiny [$-$5.8, $-$2.7]} & {\tiny [$-$10.6, $-$7.0]} & {\tiny [$-$10.9, $-$7.5]} & {\tiny [$-$15.6, $-$13.3]} \\[2pt]
all-G2 & +0.3 & +2.8$^{*}$ & +4.9$^{*}$ & +2.5$^{*}$ & +2.2$^{*}$ & +0.2 \\[-2pt]
 & {\tiny [$-$1.3, +1.9]} & {\tiny [+1.9, +3.7]} & {\tiny [+3.8, +6.0]} & {\tiny [+1.0, +3.9]} & {\tiny [+0.9, +3.4]} & {\tiny [$-$0.6, +1.0]} \\[2pt]
all-G3 & $-$9.0$^{*}$ & $-$4.3$^{*}$ & $-$4.3$^{*}$ & $-$8.7$^{*}$ & $-$9.2$^{*}$ & $-$15.8$^{*}$ \\[-2pt]
 & {\tiny [$-$10.7, $-$7.1]} & {\tiny [$-$6.3, $-$2.2]} & {\tiny [$-$5.8, $-$2.7]} & {\tiny [$-$10.6, $-$7.0]} & {\tiny [$-$10.9, $-$7.5]} & {\tiny [$-$16.9, $-$14.8]} \\[2pt]
all-G4 & $-$12.5$^{*}$ & $-$8.6$^{*}$ & $-$6.3$^{*}$ & $-$10.8$^{*}$ & $-$13.3$^{*}$ & $-$16.8$^{*}$ \\[-2pt]
 & {\tiny [$-$14.1, $-$10.9]} & {\tiny [$-$10.4, $-$6.8]} & {\tiny [$-$7.8, $-$4.7]} & {\tiny [$-$12.6, $-$9.1]} & {\tiny [$-$14.7, $-$11.7]} & {\tiny [$-$17.9, $-$15.7]} \\[2pt]
value & $-$12.5$^{*}$ & $-$8.6$^{*}$ & $-$6.3$^{*}$ & $-$10.8$^{*}$ & $-$13.3$^{*}$ & $-$16.8$^{*}$ \\[-2pt]
 & {\tiny [$-$14.1, $-$10.9]} & {\tiny [$-$10.4, $-$6.8]} & {\tiny [$-$7.8, $-$4.7]} & {\tiny [$-$12.6, $-$9.1]} & {\tiny [$-$14.7, $-$11.7]} & {\tiny [$-$17.9, $-$15.7]} \\[2pt]
time & $-$0.2$^{*}$ & +3.9$^{*}$ & +3.1$^{*}$ & +2.5$^{*}$ & +3.0$^{*}$ & +1.4$^{*}$ \\[-2pt]
 & {\tiny [$-$0.3, $-$0.1]} & {\tiny [+3.3, +4.4]} & {\tiny [+2.6, +3.6]} & {\tiny [+2.1, +2.9]} & {\tiny [+2.5, +3.4]} & {\tiny [+1.0, +1.8]} \\[2pt]
\bottomrule
\end{tabular}
}\end{table}
\begin{table}[htbp]\centering\caption{Primary matching, high-volume arm, $B=1$. The CUSUM baseline exceeds the ceiling ($\dagger$), so all comparisons in that column are descriptive.}\scriptsize\resizebox{\linewidth}{!}{% Generated by scripts/m5_paper_assets.py. Do not edit.
\begin{tabular}{lcccccc}
\toprule
Config. & Rolling $z$ & SARIMA & Poisson & Neg.\ bin. & $c$-chart & CUSUM$^{\dagger}$ \\
\midrule
none & 47.0 & 56.0 & 38.6 & 44.7 & 37.0 & 47.1 \\[2pt]
G1 & 0.0 & 0.0 & 0.0 & 0.0 & 0.0 & 0.0 \\[-2pt]
 & {\tiny [0.0, 0.0]} & {\tiny [0.0, 0.0]} & {\tiny [0.0, 0.0]} & {\tiny [0.0, 0.0]} & {\tiny [0.0, 0.0]} & {\tiny [0.0, 0.0]} \\[2pt]
G2 & $-$11.6$^{*}$ & $-$4.2$^{*}$ & $-$11.0$^{*}$ & $-$14.8$^{*}$ & $-$9.2$^{*}$ & $-$13.3$^{*}$ \\[-2pt]
 & {\tiny [$-$14.3, $-$8.8]} & {\tiny [$-$7.0, $-$1.4]} & {\tiny [$-$13.3, $-$8.7]} & {\tiny [$-$17.4, $-$12.4]} & {\tiny [$-$12.0, $-$6.0]} & {\tiny [$-$15.7, $-$11.1]} \\[2pt]
G3 & +3.3$^{*}$ & $-$1.2$^{*}$ & +1.5$^{*}$ & +2.3$^{*}$ & +2.8$^{*}$ & $-$0.6$^{*}$ \\[-2pt]
 & {\tiny [+2.4, +4.1]} & {\tiny [$-$1.9, $-$0.6]} & {\tiny [+0.9, +2.2]} & {\tiny [+1.6, +3.1]} & {\tiny [+2.0, +3.6]} & {\tiny [$-$0.9, $-$0.2]} \\[2pt]
G4 & +3.3$^{*}$ & $-$0.9$^{*}$ & +5.1$^{*}$ & +2.4$^{*}$ & +5.6$^{*}$ & +1.2$^{*}$ \\[-2pt]
 & {\tiny [+2.4, +4.3]} & {\tiny [$-$1.4, $-$0.4]} & {\tiny [+3.9, +6.5]} & {\tiny [+1.6, +3.2]} & {\tiny [+4.3, +7.0]} & {\tiny [+0.4, +2.0]} \\[2pt]
all & $-$8.8$^{*}$ & $-$4.9$^{*}$ & $-$6.6$^{*}$ & $-$13.4$^{*}$ & $-$5.5$^{*}$ & $-$7.1$^{*}$ \\[-2pt]
 & {\tiny [$-$11.5, $-$6.1]} & {\tiny [$-$7.9, $-$2.0]} & {\tiny [$-$9.1, $-$3.9]} & {\tiny [$-$16.1, $-$10.9]} & {\tiny [$-$8.5, $-$2.4]} & {\tiny [$-$9.8, $-$4.2]} \\[2pt]
all-G1 & $-$8.8$^{*}$ & $-$4.9$^{*}$ & $-$6.6$^{*}$ & $-$13.4$^{*}$ & $-$5.5$^{*}$ & $-$7.1$^{*}$ \\[-2pt]
 & {\tiny [$-$11.5, $-$6.1]} & {\tiny [$-$7.9, $-$2.0]} & {\tiny [$-$9.1, $-$3.9]} & {\tiny [$-$16.1, $-$10.9]} & {\tiny [$-$8.5, $-$2.4]} & {\tiny [$-$9.8, $-$4.2]} \\[2pt]
all-G2 & +2.7$^{*}$ & $-$1.7$^{*}$ & +4.6$^{*}$ & +1.9$^{*}$ & +7.6$^{*}$ & +2.3$^{*}$ \\[-2pt]
 & {\tiny [+1.8, +3.7]} & {\tiny [$-$2.5, $-$1.0]} & {\tiny [+3.5, +5.9]} & {\tiny [+1.0, +2.7]} & {\tiny [+6.0, +9.3]} & {\tiny [+1.1, +3.4]} \\[2pt]
all-G3 & $-$8.8$^{*}$ & $-$4.9$^{*}$ & $-$6.6$^{*}$ & $-$13.4$^{*}$ & $-$5.5$^{*}$ & $-$7.1$^{*}$ \\[-2pt]
 & {\tiny [$-$11.5, $-$6.1]} & {\tiny [$-$7.9, $-$2.0]} & {\tiny [$-$9.1, $-$3.9]} & {\tiny [$-$16.1, $-$10.9]} & {\tiny [$-$8.5, $-$2.4]} & {\tiny [$-$9.8, $-$4.2]} \\[2pt]
all-G4 & $-$11.6$^{*}$ & $-$4.2$^{*}$ & $-$11.0$^{*}$ & $-$14.8$^{*}$ & $-$9.2$^{*}$ & $-$13.3$^{*}$ \\[-2pt]
 & {\tiny [$-$14.3, $-$8.8]} & {\tiny [$-$7.0, $-$1.4]} & {\tiny [$-$13.3, $-$8.7]} & {\tiny [$-$17.4, $-$12.4]} & {\tiny [$-$12.0, $-$6.0]} & {\tiny [$-$15.7, $-$11.1]} \\[2pt]
value & $-$11.6$^{*}$ & $-$4.2$^{*}$ & $-$11.0$^{*}$ & $-$14.8$^{*}$ & $-$9.2$^{*}$ & $-$13.3$^{*}$ \\[-2pt]
 & {\tiny [$-$14.3, $-$8.8]} & {\tiny [$-$7.0, $-$1.4]} & {\tiny [$-$13.3, $-$8.7]} & {\tiny [$-$17.4, $-$12.4]} & {\tiny [$-$12.0, $-$6.0]} & {\tiny [$-$15.7, $-$11.1]} \\[2pt]
time & +2.7$^{*}$ & $-$1.7$^{*}$ & +4.6$^{*}$ & +1.9$^{*}$ & +7.6$^{*}$ & +2.3$^{*}$ \\[-2pt]
 & {\tiny [+1.8, +3.7]} & {\tiny [$-$2.5, $-$1.0]} & {\tiny [+3.5, +5.9]} & {\tiny [+1.0, +2.7]} & {\tiny [+6.0, +9.3]} & {\tiny [+1.1, +3.4]} \\[2pt]
\bottomrule
\end{tabular}
}\end{table}

\end{document}